\documentclass[letterpaper]{article}
\usepackage{aaai2027}
\usepackage[hyphens]{url}
\usepackage{graphicx}
\usepackage{natbib}
\usepackage{caption}
\usepackage{algorithm}
\usepackage{algorithmic}
\usepackage{amsmath}
\usepackage{newfloat}
\usepackage{listings}
\DeclareCaptionStyle{ruled}{labelfont=normalfont,labelsep=colon,strut=off}
\floatstyle{ruled}
\newfloat{listing}{tb}{lst}{}
\floatname{listing}{Listing}

\usepackage{booktabs}
\usepackage{multirow}
\usepackage{pgfplots}
\pgfplotsset{compat=1.18}
\usepackage{subfigure}
\usepackage{amssymb}
\usepackage{color}
\newcommand{\best}[1]{\textbf{#1}}
\newcommand{\second}[1]{\underline{#1}}
\title{CM-FTL: Federated Transfer Learning for Cross-Metric Trajectory Similarity Computation in Road Networks}
\author{
    Zhehao Dai\textsuperscript{\rm 1},
    Peilun Yang\textsuperscript{\rm 2,}\corresponding,
    Hanchen Wang\textsuperscript{\rm 1},
    Xiao Han\textsuperscript{\rm 3},
    Wenjie Zhang\textsuperscript{\rm 4},
    Ying Zhang\textsuperscript{\rm 2}
}
\affiliations{
    \textsuperscript{\rm 1}University of Technology Sydney, Australia
    \textsuperscript{\rm 2}Zhejiang Gongshang University, China\\
    \textsuperscript{\rm 3}Zhejiang University of Technology, China
    \textsuperscript{\rm 4}The University of New South Wales, Australia\\
    zhehaodai@outlook.com, peilun.yang@zjgsu.edu.cn, hanchen.wang@uts.edu.au,\\
    hahahenha@gmail.com, wenjie.zhang@unsw.edu.au, ying.zhang@zjgsu.edu.cn
}

\begin{document}

\maketitle

\begin{abstract}
Trajectory similarity learning is fundamental to trajectory data mining and is increasingly important as edge devices and unmanned aerial systems generate massive trajectory data.
Real-world trajectory applications generally require support for multiple similarity metrics.
Meeting this requirement in distributed real-world settings presents two key challenges.
First, existing approaches typically train a separate model from scratch for each metric, limiting knowledge reuse and increasing costs, while joint learning across metrics remains difficult because their supervision signals can be inconsistent or conflicting. Second, trajectory data are distributed across regions with heterogeneous distributions, leaving data-sparse regions with insufficient trajectories and labeled pairs for reliable metric-specific learning. To address these challenges, we propose CM-FTL, a federated transfer learning framework for cross-metric trajectory similarity computation. CM-FTL separates a shared trajectory encoder from metric-specific heads, enabling collaborative learning of metric-agnostic representations. For data-sparse target regions, it initializes the target model with the federatively learned encoder and uses source-region metric heads as teachers to provide soft similarity distributions, thereby transferring ranking knowledge across metrics while mitigating negative transfer. Experiments on two real-world trajectory datasets with multiple similarity metrics demonstrate the superiority of CM-FTL in knowledge transfer across metrics and regions.

\end{abstract}

\begin{links}
    \link{Code}{https://github.com/Jasonxx4/CM-FTL}
\end{links}

\section{Introduction}
Trajectory similarity learning is a fundamental problem in trajectory data mining~\cite {meng2026survey, yang2024deep}, aiming to measure how similar two trajectories are under a given notion of spatial or structural consistency. It supports a wide range of applications~\cite{ma2024more, zhu2024controltraj}, including route retrieval~\cite{yan2025correlation, deng2024learning}, mobility behavior analysis~\cite{long2025universal}, and transportation dispatching~\cite{han2025garlic}. With the rapid growth of edge devices and mobile platforms, massive trajectory data are continuously collected by different companies, platforms, and regional systems~\cite{zhu2026unitraj, zhou2025blurred}. Therefore, a practical trajectory similarity learning system should not only model trajectory relations efficiently, but also support diverse application-specific similarity requirements over distributed data.

\begin{figure}[tp!]
    \centering
    \includegraphics[width=1\linewidth]{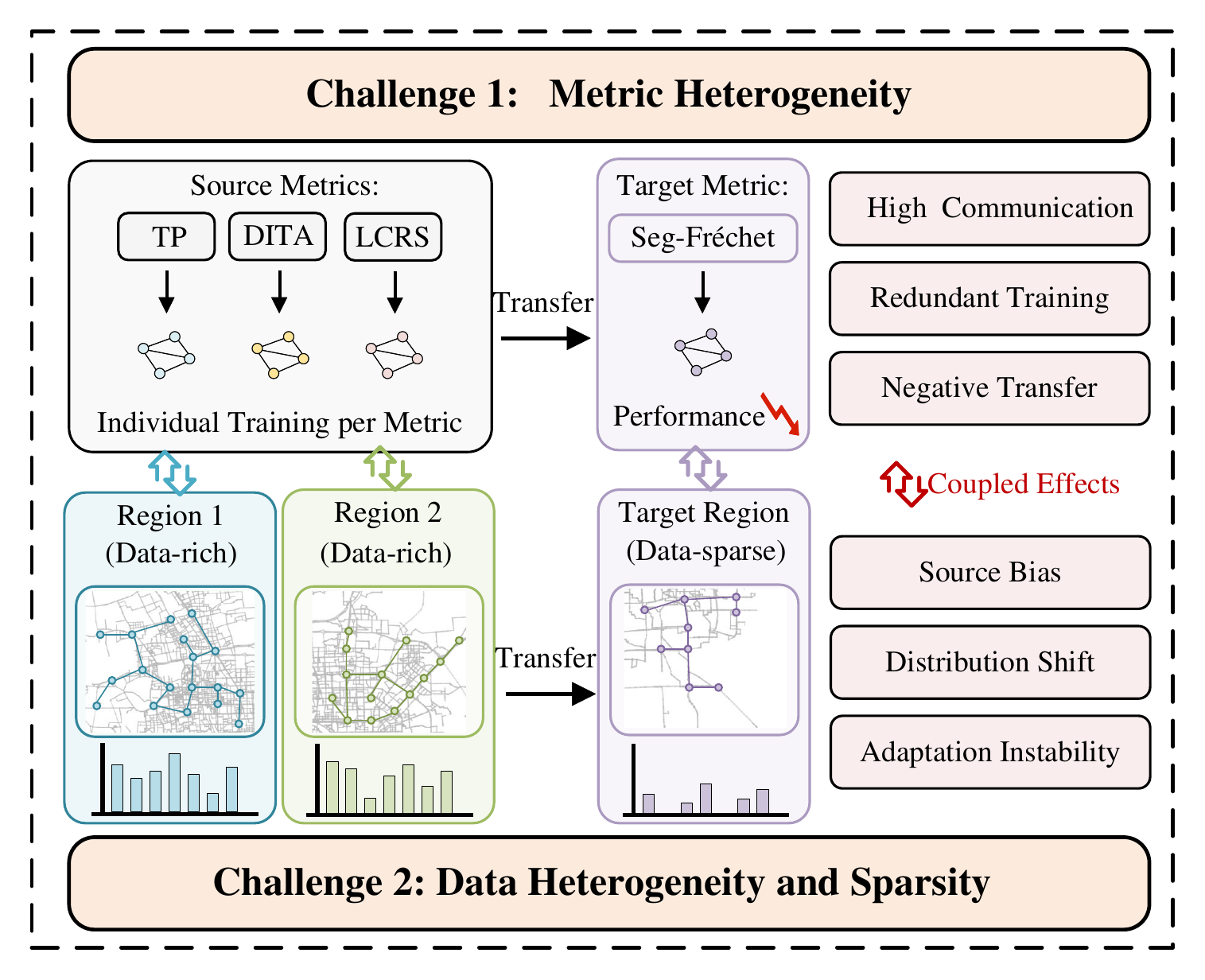}

    \caption{
    Two key challenges in cross-metric and cross-region trajectory similarity computation.
    }
    \label{fig:1}
\vspace{-2mm}
\end{figure}

Traditional trajectory similarity methods use handcrafted measures, such as
DTW~\cite{yi1998efficient}, LCSS~\cite{vlachos2002discovering}, and
Seg-Fr\'echet~\cite{xie2017distributed}. Although interpretable, these
measures require costly pairwise computation and scale poorly to large
trajectory collections. Learning-based methods~\cite{yao2019computing,
yang2022tmn} improve efficiency by encoding trajectories into compact
representations. For road-network trajectories, representations must also
capture road topology, route composition, and mobility transitions
~\cite{han2021graph}; existing methods~\cite{yang2025structure,
zhou2023grlstm, fang2022spatio} incorporate some of these signals into their
models. However, they generally assume centralized data and a single metric,
whereas real-world trajectories are distributed across regions or
organizations~\cite{miao2025federated}, and different applications require
different similarity notions. This mismatch creates two coupled challenges,
as illustrated in Figure~\ref{fig:1}: metric heterogeneity and cross-region data
heterogeneity with data sparsity.

The first challenge is metric heterogeneity. Different downstream applications rely on different trajectory similarity definitions: some emphasize geometric shape, while others focus on temporal alignment, edit-style differences, or road-network constraints. Training a separate model for each metric incurs redundant computation and communication and prevents the sharing of generalizable structural knowledge across metrics.
Although sharing a common model across metrics can reduce such computational and communication overhead, the supervision signals of different metrics may be inconsistent or even conflicting. Naively optimizing such a shared model may therefore cause it to overfit metric-specific decision rules or suffer from negative transfer. An effective model should learn reusable metric-agnostic trajectory representations while preserving metric-specific decision rules.

The second challenge is cross-region federated transfer under data heterogeneity and sparsity. In real-world trajectory services, raw trajectories are distributed across regions or organizations and often cannot be shared because of privacy, commercial, and data-governance constraints. Federated learning provides a natural way to train models without centralizing such data. However, regional clients are strongly non-IID because their road structures, mobility patterns, and data densities differ, making a single globally aggregated model difficult to adapt to every region. The problem is particularly severe for a new region with few local trajectories and limited similarity annotations, which cannot learn reliable metric-specific representations from scratch. Effective transfer should reuse structural and metric knowledge from data-rich source regions while keeping trajectories local. However, existing trajectory similarity methods generally overlook the challenges of metric heterogeneity and cross-region data heterogeneity, which limits their practicality.

To address both challenges, we propose CM-FTL, a federated transfer learning framework for cross-metric trajectory similarity computation.
To learn transferable trajectory representations, CM-FTL decouples metric-agnostic structural learning from metric-specific similarity estimation. It learns a shared trajectory encoder through federated training across source regions, while preserving separate metric-specific modules to capture heterogeneous similarity definitions. For a data-sparse target region, CM-FTL reuses the shared encoder and transfers multi-metric knowledge from source models through cross-metric soft-ranking distillation, enabling effective adaptation without sharing raw trajectories.
Our contributions are summarized as follows:

\begin{itemize}
    \item We propose CM-FTL, a unified federated transfer learning framework for road-network trajectory similarity computation. To the best of our knowledge, this is the first study of federated transfer learning for trajectory similarity computation across both metrics and regions under few-shot target-region supervision.
    \item
    CM-FTL federatively learns a shared trajectory encoder while retaining metric-specific components locally, transferring knowledge from source metrics to the target model through similarity-ranking distillation.
    These mechanisms support communication-efficient knowledge transfer across heterogeneous similarity metrics and geographic regions simultaneously.
    \item Experiments on two real-world trajectory datasets with multiple similarity metrics demonstrate the effectiveness and efficiency of CM-FTL in transferring knowledge across metrics and regions.
\end{itemize}

\section{Related Work}
\noindent \textbf{Trajectory Similarity Learning.}
T3S~\cite{yang2021t3s} combines LSTM and self-attention to capture sequential dependencies for efficient similarity retrieval.
GTS~\cite{han2021graph} learns trajectory-aware POI embeddings via random walks and combines GNN with LSTM to model road networks and trajectory sequences.
ST2Vec~\cite{fang2022spatio} jointly models spatial paths and temporal dynamics on road networks.
SPGMT~\cite{yang2025structure} learns road-node representations from local structural and global positional information.
Despite their effectiveness, these methods focus on centralized learning over pooled raw trajectories.

\noindent \textbf{Federated Transfer Learning for Trajectories.}

FedAvg~\cite{mcmahan2017communication} provides a standard federated learning framework that aggregates local model updates without exchanging raw data, while federated transfer learning~\cite{liu2020secure} further transfers knowledge from data-rich source domains to data-scarce target domains under federated constraints. Personalized federated learning methods split the model into a shared representation and local heads~\cite{arivazhagan2019federated,collins2021exploiting}.
Recent federated trajectory similarity methods, such as CrossSim~\cite{cao2025crosssim}, combine spatial and structural features with contrastive and federated learning for privacy-preserving retrieval across isolated systems. F-TSL~\cite{miao2025federated} mitigates client heterogeneity through privacy-preserving clustering and hierarchical aggregation.
Nevertheless, these methods support only a single metric.

\section{Preliminaries}
\noindent \textbf{Definition 1 (Trajectory).}
A trajectory is a sequence of spatial points
$T = \{p_1, p_2, \ldots, p_n\}$,
where each point $p_i = (lon_i, lat_i)$ denotes a geographic coordinate, and $n$ is the total number of points.

\noindent \textbf{Definition 2 (Trajectory Similarity Learning).}
Given a trajectory metric $d_m$ and a trajectory pair $(T_i,T_j)$,
trajectory similarity learning aims to learn an encoder $f_\theta$ by
\begin{equation}
\arg\min_{\theta}
\left|
\ell\big(f_\theta(T_i),f_\theta(T_j)\big)
-
d_m(T_i,T_j)
\right|,
\end{equation}
where $\ell$ denotes the distance between trajectory embeddings, which
approximates the original metric $d_m$.

\noindent \textbf{Definition 3 (Federated Transfer Learning for Cross-metric Similarity Computation).}
As trajectory data are collected and used across regions, source regions $r \in \mathcal{R}_s$ with local datasets $D^{(r)}$ collaboratively learn a global model $\theta_s$ under multiple metrics without sharing raw data.
The goal is to transfer the learned model to a data-sparse target region $R_t$ and adapt it to a different target metric.

\begin{figure*}[tp!]
    \centering
    \includegraphics[width=0.93\linewidth]{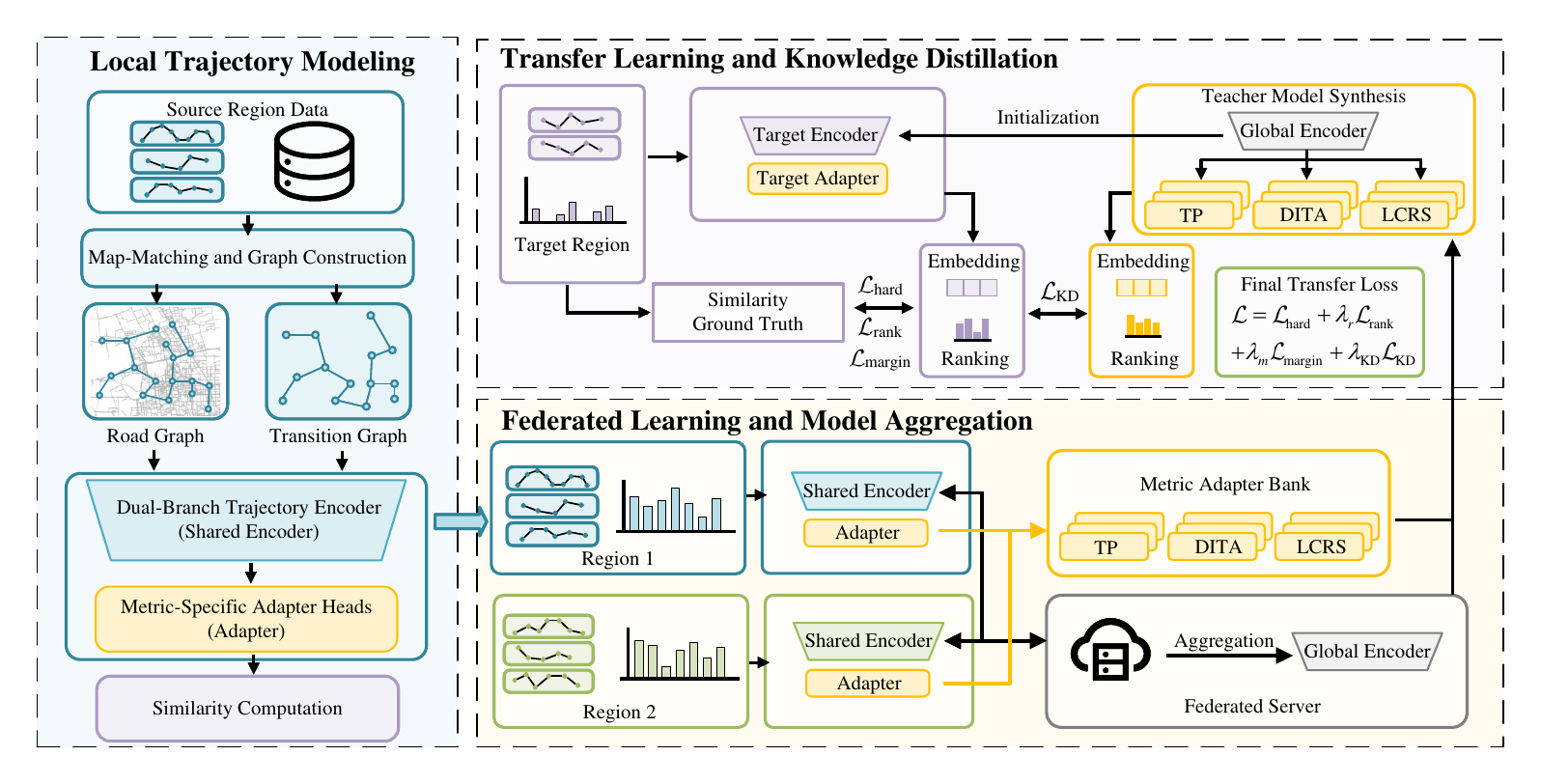}
    \caption{
    The framework overview of CM-FTL.
    }
    \label{fig:framework}

\end{figure*}

\section{Methodology}
As shown in Figure~\ref{fig:framework}, CM-FTL consists of three stages:
(1) local trajectory modeling, where each regional client preprocesses its road network and trains a shared trajectory encoder with local metric-specific heads to learn trajectory representations;
(2) federated learning and model aggregation, where shared encoders are aggregated across source regions while metric-specific heads remain local; and
(3) transfer learning and knowledge distillation, where the global encoder initializes the target model, and knowledge from source-region metric heads is distilled into the target model via a soft ranking loss that preserves relative similarities among candidates.

\subsection{Local Trajectory Modeling}
\noindent \textbf{Data Preprocessing.}
Given the local road network $G_r=(V_r, E_r)$ and the raw trajectory set $T_r$ of the $r$-th region, each client first performs map matching locally to convert GPS sequences into time-ordered road-node or road-segment sequences. CM-FTL constructs a road-topology graph $G_r^{\mathrm{road}}$ and a
mobility-transition graph $G_r^{\mathrm{mob}}$ for each region. The road-topology graph captures static connectivity between road segments, with edge weights $w^{road}_{ij}$ computed from the road adjacency cost $e^{road}_{ij}$:
\begin{equation}
    w^{road}_{ij}=(e^{road}_{ij})^{-1/2}.
\end{equation}

The mobility-transition graph captures dynamic continuity in local mobility behaviour. Its edge weight is derived from the transition strength $e^{mob}_{ij}$ between adjacent road segments and clipped to a stable range:
\begin{equation}
    w^{mob}_{ij}=\mathrm{Clip}(e^{mob}_{ij},10^{-6},1.0),
\end{equation}
where $w^{\mathrm{mob}}_{ij}$ denotes the transition-based edge weight, and $\mathrm{Clip}(x,a,b)$ restricts $x$ to the interval $[a,b]$.
The road-topology graph provides physical reachability constraints, whereas the trajectory-transition graph provides mobility-behaviour constraints; together, they serve as structural inputs for local trajectory representation learning.

\noindent \textbf{Dual-Branch Trajectory Encoding.}
The local trajectory similarity model consists of a dual-branch graph encoder, a trajectory sequence encoder, and metric-specific adapter heads. The two graph branches are designed to separate static road structure from dynamic mobility patterns, so the model can learn both how roads are connected and how trajectories actually move within a region.
In the topology branch, the Road GCN operates on $G_r^{\mathrm{road}}$. This branch captures static structural properties such as road connectivity, local network topology, and spatial proximity between road segments:
\begin{equation}
    \mathbf{h}^{road}_i=\mathrm{GCN}_{road}(v_i,G^{road}_r),
\end{equation}
where $\mathbf{h}^{road}_i$ is the road-topology representation of node $v_i$. In the mobility branch, the Mobility GCN operates on $G_r^{\mathrm{mob}}$. This branch captures dynamic travel regularities, including frequently observed transitions, commuting flows, and region-specific movement preferences:
\begin{equation}
    \mathbf{h}^{mob}_i=\mathrm{GCN}_{mob}(v_i,G^{mob}_r),
\end{equation}
where $\mathbf{h}^{mob}_i$ is the mobility-aware representation of node $v_i$.
The two node representations are then fused to balance physical road constraints and empirical mobility patterns:
\begin{equation}
    \mathbf{h}_i=\phi([\mathbf{h}^{road}_i;\mathbf{h}^{mob}_i]),
\end{equation}
where $[\cdot;\cdot]$ denotes vector concatenation, $\phi(\cdot)$ is a learnable fusion function, and $\mathbf{h}_i$ is the fused node representation.

For a trajectory $T=(v_1,\ldots,v_n)$, the fused node representations are arranged as a graph-aware sequence:
\begin{equation}
    \mathbf{X}^{G}_T=(\mathbf{h}_{v_1},\ldots,\mathbf{h}_{v_n}),
\end{equation}
where $\mathbf{X}^{G}_T$ denotes the node embedding sequence of $T$. To model long-range dependencies among road segments, this sequence is encoded by a Transformer Encoder:
\begin{equation}
    \mathbf{X}^{TRM}_T=\mathrm{TransEnc}(\mathbf{X}^{G}_T,\mathbf{Q},\mathbf{K},\mathbf{V}),
\end{equation}
where $\mathbf{Q}$, $\mathbf{K}$, and $\mathbf{V}$ are the query, key, and value projections of $\mathbf{X}^{G}_T$. Attention pooling is then applied to obtain the graph-based trajectory representation $\mathbf{z}^{graph}_T$.
Meanwhile, an LSTM encodes the coordinate sequence $(\mathbf{g}_1,\ldots,\mathbf{g}_n)$ to preserve continuous geometric information:
\begin{equation}
    \mathbf{h}^{coord}_i,\mathbf{c}^{coord}_i=
    \mathrm{LSTM}(\mathbf{g}_i,\mathbf{h}^{coord}_{i-1},\mathbf{c}^{coord}_{i-1}),
\end{equation}
where $\mathbf{g}_i$, $\mathbf{h}^{coord}_i$, and $\mathbf{c}^{coord}_i$ denote the coordinate feature, hidden state, and cell state at step $i$, respectively. The coordinate-based representation $\mathbf{z}^{coord}_T$ is obtained by aggregating LSTM hidden states.
The final trajectory representation combines graph semantics and coordinate dynamics:
\begin{equation}
    \mathbf{z}_T=\psi(\mathbf{z}^{graph}_T,\mathbf{z}^{coord}_T),
\end{equation}
where $\mathbf{z}^{graph}_T$ denotes the graph-based trajectory representation, $\mathbf{z}^{coord}_T$ denotes the coordinate-based trajectory representation, $\psi(\cdot)$ is a learnable fusion function, and $\mathbf{z}_T$ is the final trajectory embedding.

\begin{figure}[tp!]
    \centering
    \includegraphics[width=1\linewidth]{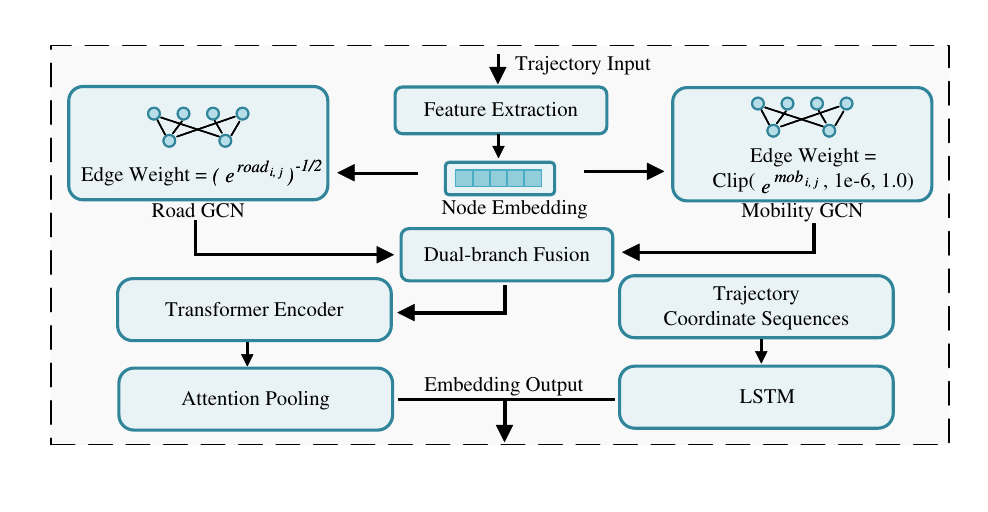}
    \caption{
    Dual-Branch Trajectory Encoder.
    }
    \label{fig:local_network}
\end{figure}

\subsection{Federated Learning and Model Aggregation}
In real-world scenarios, trajectory data are typically collected and maintained separately across regions with different road networks and mobility patterns, while applications in these regions may impose distinct similarity requirements.
These regional and metric variations make it challenging to learn transferable trajectory representations, while privacy constraints prevent raw trajectories from being centrally shared. To address these challenges, CM-FTL performs federated representation learning across source regions. Each region jointly trains a shared trajectory encoder $E_{\theta}$ and local metric-specific heads $A_m$ on its private data. To support multiple metrics with low communication overhead, only the parameters of the shared encoder are uploaded and aggregated in each round, while the metric-specific heads remain local during federated training. Specifically, for a trajectory $T$, $E_{\theta}$ extracts a shared representation, which is mapped by $A_m$ to the metric-specific representation:
\begin{equation}
    \mathbf{z}_{T}^{m}=A_m\left(E_{\theta}(T)\right),
\end{equation}
where $T$ denotes an input trajectory, and $\mathbf{z}^{m}_T$ is the metric-adapted trajectory embedding. This design allows different metrics, such as TP and DITA, to share most parameters while retaining only a few metric-specific parameters.

At communication round $t$, the server broadcasts the current global encoder parameters $\theta^t$ to all participating clients. The $r$-th client then optimizes the shared encoder and its local metric adapters using local trajectory pairs and metric labels, obtaining updated encoder parameters $\theta^{t+1}_r$. After local training, the client uploads only the shared encoder update. Raw trajectories, map-matching results, distance matrices, and transition statistics remain on the client. The server aggregates the uploaded encoder parameters according to the sample size or predefined client weights:
\begin{equation}
    \theta^{t+1}=\sum_{r=1}^{R}\alpha_r\theta^{t+1}_r,\quad
\sum_{r=1}^{R}\alpha_r=1,
\end{equation}
where $R$ is the number of participating regions and $\alpha_r$ is the aggregation weight of region $r$. Through this process, the global encoder gradually captures transferable trajectory knowledge, including road-sequence composition, mobility continuity, and the correspondence between trajectory geometry and road-network semantics. The adapter heads further model metric-specific preferences with limited additional parameters, enabling multi-metric trajectory similarity learning under low communication overhead. After the final round, each source region uploads its heads once, and the server averages them per metric to form the metric adapter bank in Figure~\ref{fig:framework}, which is reused for target-region transfer.

\subsection{Transfer Learning and Knowledge Distillation}
To adapt the federatively learned similarity knowledge to a data-sparse target region, CM-FTL introduces an objective with four complementary losses. Overall, it jointly preserves target-metric similarity relations and distills transferable ranking knowledge from source-metric teachers, thereby mitigating negative transfer caused by metric heterogeneity.

The target student model is initialized with the federatively learned global encoder, and each source metric yields a frozen teacher that pairs this encoder with the corresponding averaged head from the adapter bank; only the student encoder and target head are updated.
Given a target trajectory triplet $(T_a,T_p,T_n)$, where $T_a$, $T_p$, and $T_n$ denote the anchor, positive, and negative trajectories, let
$\hat{\mathbf{d}}_a$ and $\mathbf{d}_a^{\mathrm{tar}}$
denote the predicted and target-metric contrastive distance vectors of the triplet, respectively.
The hard loss is defined as:
\begin{equation}
\mathcal{L}_{\mathrm{hard}}
=
\left\|
\exp\left(-\frac{\hat{\mathbf{d}}_a}{\tau_s}\right)
-
\exp\left(-\frac{\mathbf{d}_a^{\mathrm{tar}}}{\tau_s}\right)
\right\|_2^2,
\end{equation}
where $\tau_s$ controls the distance-to-similarity transformation. This loss calibrates the predicted similarities to the labeled target-metric similarities.

To better capture relative similarity relationships among trajectories, CM-FTL exploits a ranking loss that prioritizes the relative ordering of candidates.
For each $T_a$, we convert the predicted and target-metric distance vectors over $\mathcal{C}_a$ into ranking distributions and define the target-ranking loss as:
\begin{equation}
\mathbf{p}_a^{\mathrm{tar}}
=
\mathrm{softmax}
\left(-\frac{\mathbf{d}_a^{\mathrm{tar}}}{\tau_r}\right),
\mathbf{p}_a^{\mathrm{stu}}=
\mathrm{softmax}
\left(-\frac{\hat{\mathbf{d}}_a}{\tau_r}\right),
\end{equation}
\begin{equation}
    \mathcal{L}_{\mathrm{rank}}
=
D_{\mathrm{KL}}
\left(
\mathbf{p}_a^{\mathrm{tar}}
\parallel
\mathbf{p}_a^{\mathrm{stu}}
\right),
\end{equation}
where $\tau_r$ is the ranking temperature.
$\mathcal{L}_{\mathrm{rank}}$ encourages the student to preserve the relative
ordering of candidate trajectories under the target metric.

To ensure that the positive trajectory is closer to the anchor than the negative one, we define the margin loss as:
\begin{equation}
\mathcal{L}_{\mathrm{margin}}
=
\left[
\hat{d}_{ap}-\hat{d}_{an}+\delta
\right]_{+},
\end{equation}
where $[x]_{+}=\max(x,0)$, $\delta$ is the margin, and $\mathcal{L}_{\mathrm{margin}}$ ensures that the positive trajectory is closer to the anchor than the negative trajectory.

Let $\mathbf{q}_a^{T}$ denote the soft ranking distribution provided by the source-metric teachers and $\mathbf{q}_a^{S}$ the corresponding student distribution. The distillation loss is:
\begin{equation}
\mathcal{L}_{\mathrm{KD}}
=
D_{\mathrm{KL}}
\left(
\mathbf{q}_a^{T}
\parallel
\mathbf{q}_a^{S}
\right),
\end{equation}
where $D_{\mathrm{KL}}$ denotes the KL divergence, $\mathcal{L}_{\mathrm{KD}}$ transfers relative ranking knowledge from multiple source metrics
without directly imposing potentially conflicting hard metric labels.

The final transfer objective combines all four losses:
\begin{equation}
\mathcal{L}
=
\mathcal{L}_{\mathrm{hard}}
+\lambda_r\mathcal{L}_{\mathrm{rank}}
+\lambda_m\mathcal{L}_{\mathrm{margin}}
+\lambda_{\mathrm{KD}}\mathcal{L}_{\mathrm{KD}},
\end{equation}
where $\lambda_r$, $\lambda_m$, and $\lambda_{\mathrm{KD}}$ are the corresponding loss weights.

\subsection{Complexity Analysis}
The computational cost of CM-FTL arises from trajectory and graph encoding, cross-metric distillation, and federated aggregation. For a trajectory of length $L$ and hidden dimension $d$, the Transformer encoder costs $O(L^2d + Ld^2)$, where $O(L^2d)$ comes from self-attention. The spatial graph encoder adds $O(S(|E|d + |V|d^2))$, with $S$ graph layers. Metric adapters, attention pooling, and distance computation only introduce linear or $O(d^2)$-level overhead. In the transfer stage, using $M$ source-metric teachers increases the encoding cost to $O((M+1)(L^2d + Ld^2))$, while federated aggregation costs $O(KP)$ per round for $K$ clients and $P$ parameters. Therefore, the overall complexity is dominated by Transformer self-attention and teacher-bank inference during cross-metric transfer.

\section{Experiments}
\subsection{Experimental Setup}
\noindent \textbf{Datasets.}
We evaluate our method on two real-world trajectory datasets: Beijing and Porto. Following prior road-network-based trajectory studies~\cite{fang2022spatio}, raw GPS trajectories are map-matched to the corresponding road networks~\cite{newson2009hidden}. For each dataset, we randomly sample 50,000 trajectories for experiments. The dataset statistics are summarized in Table~\ref{tab:dataset_statistics}.

\begin{table}[htbp]
\small
\centering
\begin{tabular}{ccccc}
\hline
\textbf{Dataset} & \textbf{Trajectories} & \textbf{Avg. Len.} & \textbf{Vertices} & \textbf{Edges} \\
\hline
Beijing & 786,801 & 101 & 86,484 & 171,135 \\
Porto & 1,701,238 & 81 & 75,265 & 135,133 \\
\hline
\end{tabular}
\caption{Statistics of the Datasets.}
\label{tab:dataset_statistics}
\end{table}

\noindent \textbf{Baselines.}
We compare our method with two groups of baselines. The first group includes trajectory similarity learning methods, T3S~\cite{yang2021t3s}, GTS~\cite{han2021graph}, ST2Vec~\cite{fang2022spatio}, and SPGMT~\cite{yang2025structure}, which are adapted with FedAvg~\cite{mcmahan2017communication} for federated transfer evaluation. The second group includes federated trajectory similarity learning methods, CrossSim~\cite{cao2025crosssim} and F-TSL~\cite{miao2025federated}.

\noindent \textbf{Evaluation Metrics.}
We report six evaluation metrics, including HR@10, HR@50, R10@50, R1@1, R1@10, and R1@50, and use four heuristic trajectory distance measures as similarity references: TP, DITA, Seg-Fr\'echet, and LCRS.

\noindent \textbf{Implementation Details.}
We partition each dataset into 20 clients by geographic region, with each client's trajectories split into training, validation, and test sets at a ratio of 3:1:6. We use 19 clients for FL and reserve one client as the target region for transfer evaluation. To simulate data sparsity, only 10\% of the target client's training data is used. The federated and transfer stages are run for 100 rounds and 50 epochs, respectively. More details are provided in the Appendix.

\begin{table*}[t]
\centering
\scriptsize
\renewcommand{\arraystretch}{0.8}
\resizebox{\linewidth}{!}{
\begin{tabular}{llcccccccccccc}
\toprule
\multirow{2}{*}{Dataset} & \multirow{2}{*}{Method}
& \multicolumn{6}{c}{\textbf{TP} (Target Metric)}
& \multicolumn{6}{c}{\textbf{DITA} (Target Metric)} \\
\cmidrule(lr){3-8} \cmidrule(lr){9-14}
& & HR@10 & HR@50 & R10@50 & R1@1 & R1@10 & R1@50
  & HR@10 & HR@50 & R10@50 & R1@1 & R1@10 & R1@50 \\
\midrule
\multirow{7}{*}{Beijing}
& T3S+FL    & 0.1595 & 0.2789 & 0.4158 & 0.0721 & 0.2747 & 0.5557 & 0.2297 & 0.3405 & 0.5475 & 0.1002 & 0.4102 & 0.7215 \\
& GTS+FL    & 0.2067 & 0.3611 & 0.5420 & 0.0803 & 0.3474 & 0.6948 & 0.2575 & 0.3742 & 0.5983 & 0.1251 & 0.4506 & 0.7570 \\
& ST2Vec+FL & 0.1779 & 0.3236 & 0.4786 & 0.0690 & 0.2939 & 0.6242 & 0.2538 & \underline{0.3820} & 0.5960 & 0.1192 & 0.4399 & 0.7511 \\
& SPGMT+FL  & 0.1791 & 0.3205 & 0.4750 & 0.0775 & 0.3013 & 0.6109 & 0.2469 & 0.3654 & 0.5800 & 0.1196 & 0.4407 & 0.7370 \\
& CrossSim  & \underline{0.2376} & \underline{0.3759} & \underline{0.5784} & \underline{0.1066} & \underline{0.4107} & \underline{0.7389} & \underline{0.2656} & 0.3813 & \underline{0.6270} & \underline{0.1273} & \underline{0.4822} & \underline{0.7880} \\
& F-TSL     & 0.1822 & 0.3086 & 0.4460 & 0.0801 & 0.3122 & 0.5769 & 0.2352 & 0.3442 & 0.5594 & 0.1107 & 0.4207 & 0.7319 \\
& \textbf{CM-FTL}
              & \textbf{0.2724} & \textbf{0.4234} & \textbf{0.6403} & \textbf{0.1266} & \textbf{0.4677} & \textbf{0.7965}
              & \textbf{0.3053} & \textbf{0.4238} & \textbf{0.6897} & \textbf{0.1596} & \textbf{0.5503} & \textbf{0.8428} \\
\midrule
\multirow{7}{*}{Porto}
& T3S+FL    & 0.1248 & 0.2415 & 0.3380 & 0.0496 & 0.1985 & 0.4461 & 0.1480 & 0.2510 & 0.4017 & 0.0629 & 0.2565 & 0.5512 \\
& GTS+FL    & 0.1368 & 0.2500 & 0.3525 & 0.0507 & 0.2221 & 0.4524 & 0.1701 & 0.2810 & 0.4399 & 0.0775 & 0.2958 & 0.5986 \\
& ST2Vec+FL & 0.1326 & \underline{0.2575} & 0.3641 & 0.0528 & 0.2133 & 0.4723 & \underline{0.1972} & \underline{0.3154} & \underline{0.4859} & \underline{0.0921} & \underline{0.3438} & 0.6381 \\
& SPGMT+FL  & 0.1399 & 0.2451 & 0.3546 & \underline{0.0583} & 0.2284 & 0.4611 & 0.1944 & 0.3141 & 0.4750 & 0.0786 & 0.3202 & 0.6215 \\
& CrossSim  & \underline{0.1464} & 0.2556 & \underline{0.3709} & 0.0550 & \underline{0.2345} & \underline{0.4812} & 0.1918 & 0.3150 & 0.4835 & 0.0819 & 0.3202 & \underline{0.6394} \\
& F-TSL     & 0.1409 & 0.2529 & 0.3616 & 0.0552 & 0.2301 & 0.4631 & 0.1759 & 0.3050 & 0.4744 & 0.0699 & 0.3084 & 0.6267 \\
& \textbf{CM-FTL}
              & \textbf{0.1631} & \textbf{0.2608} & \textbf{0.3934} & \textbf{0.0803} & \textbf{0.2845} & \textbf{0.5277}
              & \textbf{0.2076} & \textbf{0.3408} & \textbf{0.5341} & \textbf{0.1017} & \textbf{0.3779} & \textbf{0.7055} \\
\midrule
\multirow{2}{*}{Dataset} & \multirow{2}{*}{Method}
& \multicolumn{6}{c}{\textbf{LCRS} (Target Metric)}
& \multicolumn{6}{c}{\textbf{Seg-Fr\'echet} (Target Metric)} \\
\cmidrule(lr){3-8} \cmidrule(lr){9-14}
& & HR@10 & HR@50 & R10@50 & R1@1 & R1@10 & R1@50
  & HR@10 & HR@50 & R10@50 & R1@1 & R1@10 & R1@50 \\
\midrule
\multirow{7}{*}{Beijing}
& T3S+FL    & 0.0563 & 0.1124 & 0.1745 & 0.0270 & 0.1131 & 0.2657 & 0.2119 & 0.3381 & 0.5254 & 0.0947 & 0.3807 & 0.6867 \\
& GTS+FL    & 0.0773 & 0.1192 & 0.1995 & 0.0360 & 0.1537 & 0.3132 & \underline{0.2487} & \underline{0.3805} & \underline{0.5878} & \underline{0.1120} & \underline{0.4471} & 0.7490 \\
& ST2Vec+FL & 0.0681 & 0.1102 & 0.1859 & 0.0329 & 0.1393 & 0.2969 & 0.2386 & 0.3724 & 0.5796 & 0.1078 & 0.4248 & \underline{0.7529} \\
& SPGMT+FL  & 0.0791 & 0.1311 & 0.2235 & 0.0381 & 0.1567 & 0.3455 & 0.2267 & 0.3529 & 0.5483 & 0.0995 & 0.4100 & 0.7143 \\
& CrossSim  & 0.0815 & 0.1270 & 0.2122 & 0.0414 & 0.1593 & 0.3367 & 0.2245 & 0.3546 & 0.5558 & 0.0958 & 0.3982 & 0.7274 \\
& F-TSL     & \underline{0.1040} & \underline{0.1581} & \underline{0.2702} & \underline{0.0575} & \underline{0.2082} & \underline{0.4143} & 0.2313 & 0.3600 & 0.5599 & 0.0976 & 0.4097 & 0.7247 \\
& \textbf{CM-FTL}
              & \textbf{0.1674} & \textbf{0.2362} & \textbf{0.3908} & \textbf{0.0970} & \textbf{0.3261} & \textbf{0.5687}
              & \textbf{0.2920} & \textbf{0.4264} & \textbf{0.6665} & \textbf{0.1434} & \textbf{0.5256} & \textbf{0.8291} \\
\midrule
\multirow{7}{*}{Porto}
& T3S+FL    & 0.0560 & 0.1084 & 0.1652 & 0.0198 & 0.1029 & 0.2544 & 0.1688 & 0.2879 & 0.4529 & 0.0677 & 0.3047 & 0.6114 \\
& GTS+FL    & 0.0715 & 0.1270 & 0.2013 & 0.0320 & 0.1371 & 0.3071 & 0.1904 & 0.3216 & 0.5007 & \underline{0.0744} & 0.3429 & 0.6582 \\
& ST2Vec+FL & 0.0784 & 0.1242 & 0.2091 & 0.0388 & 0.1565 & 0.3265 & 0.1899 & 0.3215 & 0.4971 & \underline{0.0744} & \underline{0.3449} & 0.6485 \\
& SPGMT+FL  & \underline{0.0859} & 0.1343 & \underline{0.2236} & \underline{0.0449} & \underline{0.1683} & \underline{0.3394} & \underline{0.1919} & \underline{0.3218} & \underline{0.5016} & 0.0729 & 0.3447 & \underline{0.6656} \\
& CrossSim  & 0.0769 & 0.1220 & 0.2029 & 0.0408 & 0.1528 & 0.3206 & 0.1751 & 0.3044 & 0.4732 & 0.0712 & 0.3058 & 0.6250 \\
& F-TSL     & 0.0793 & \underline{0.1363} & 0.2233 & 0.0403 & 0.1556 & 0.3385 & 0.1819 & 0.3115 & 0.4790 & 0.0699 & 0.3296 & 0.6363 \\
& \textbf{CM-FTL}
              & \textbf{0.1092} & \textbf{0.1683} & \textbf{0.2826} & \textbf{0.0584} & \textbf{0.2214} & \textbf{0.4268}
              & \textbf{0.2167} & \textbf{0.3559} & \textbf{0.5548} & \textbf{0.0825} & \textbf{0.3862} & \textbf{0.7151} \\
\bottomrule
\end{tabular}
}
\caption{Cross-metric transfer performance on Beijing and Porto.
Each metric block denotes the target metric, while the remaining three metrics are used as source metrics for teacher-guided transfer.}
\label{tab:main_results}
\end{table*}

\subsection{Experimental Results}
\noindent \textbf{Overall Accuracy.}
Table~\ref{tab:main_results} summarizes the results on Beijing and Porto under four target distance measures, with the best and second-best results highlighted in bold and underlined, respectively. CM-FTL ranks first in all 48 experimental settings, covering both datasets, four target metrics, and six evaluation criteria. Relative to the strongest baseline in each column, it achieves average relative gains of 13.82\%, 11.36\%, 40.16\%, and 13.58\% for TP, DITA, LCRS, and Seg-Fr\'echet, respectively. Aggregated over the 24 entries for each dataset, the average relative gain is 24.04\% on Beijing and 15.42\% on Porto.
Although CrossSim, F-TSL, and SPGMT are competitive in specific settings, no single baseline performs consistently well across all datasets and evaluation criteria. In contrast, CM-FTL achieves the best results in every setting, demonstrating the effectiveness of its joint spatial and sequential modeling and multi-source soft-ranking distillation. Overall, these results support the robustness of CM-FTL to both regional distribution shifts and metric heterogeneity, while indicating that its benefits vary with both dataset characteristics and the target distance measure.

\begin{figure*}[tp!]
    \centering
    \includegraphics[width=1\linewidth]{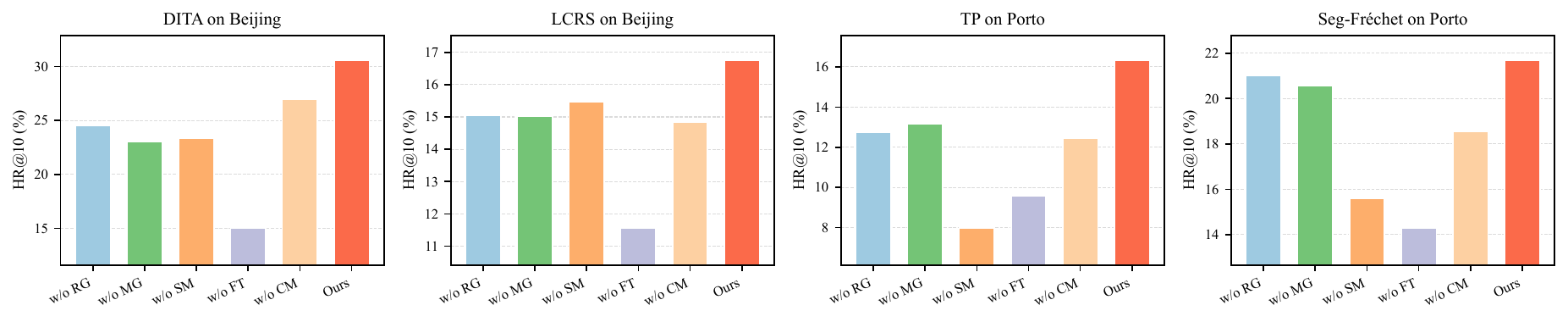}
    \caption{
    Ablation study on the Beijing and Porto datasets.
    }
    \label{fig:ablation}
\end{figure*}

\noindent \textbf{Ablation Study.}
Figure~\ref{fig:ablation} reports the HR@10 ablation results on four
representative dataset-metric settings from Beijing and Porto. The variants are defined as follows: (1)w/o RG denotes removing the road-topology GCN branch, (2)w/o MG denotes removing the mobility-transition GCN branch, (3)w/o SM denotes removing the sequence modeling module, (4)w/o FT denotes removing the federated transfer mechanism, (5)w/o CM denotes removing cross-metric transfer.

As shown in Figure~\ref{fig:ablation}, removing any component consistently reduces HR@10. The w/o FT variant causes the largest drop, from 30.53\% to 15.03\% on Beijing-DITA, highlighting the importance of federated transfer when target data are limited. The degradation of w/o SM confirms the value of trajectory sequence modeling, while the declines of w/o RG and w/o MG show that road topology and mobility transitions provide complementary information.
The lower performance of w/o CM further demonstrates the benefit of sharing knowledge across metrics. Overall, these results validate both the individual components and their integration within CM-FTL.

\begin{table}[t]
\centering
\small
\renewcommand{\arraystretch}{0.7}
\setlength{\tabcolsep}{4pt}
\begin{tabular}{lcccc}
\toprule
\multirow{2}{*}{Source metrics}
& \multicolumn{2}{c}{Soft distribution}
& \multicolumn{2}{c}{Hard pseudo label} \\
\cmidrule(lr){2-3} \cmidrule(lr){4-5}
& HR@10 & R1@10
& HR@10 & R1@10 \\
\midrule
\textit{Encoder only}
& / & /
& 0.2463 & 0.4405 \\
\midrule
TP
& 0.2614 & 0.4798
& 0.1350 & 0.2591 \\
DITA
& 0.2577 & 0.4704
& 0.1246 & 0.2336 \\
LCRS
& 0.2592 & 0.4733
& 0.1097 & 0.2039 \\
\midrule
TP + DITA
& 0.2801 & 0.4995
& 0.1288 & 0.2386 \\
TP + LCRS
& 0.2832 & 0.5073
& 0.1214 & 0.2314 \\
DITA + LCRS
& 0.2774 & 0.4916
& 0.1164 & 0.2281 \\
\midrule
TP + DITA + LCRS
& 0.2920 & 0.5256
& 0.1299 & 0.2412 \\
\bottomrule
\end{tabular}
\caption{Comparison of transfer strategies and source-metric subsets. \textit{Encoder only} uses the shared encoder and local hard-label supervision
without source-metric transfer.
}
\label{tab:source_metric_subset_segf_beijing}
\end{table}

\noindent \textbf{Effect of Source-Metric and Soft Distribution Distillation.}
Table~\ref{tab:source_metric_subset_segf_beijing} compares soft distribution distillation with hard pseudo-label transfer when Seg-Fr\'echet is the target metric in the Beijing dataset.
In the soft setting, each source-metric teacher provides a soft ranking distribution over candidate trajectories, which preserves relative similarities among candidates rather than assigning a single hard positive label. In the hard setting, the top-ranked candidate under the source metric is converted into a hard pseudo label for target training.
The hard variant consistently performs worse than the encoder-only baseline, showing that directly transferring hard source-metric decisions can introduce negative transfer when source and target metrics produce inconsistent rankings. In contrast, soft distribution distillation consistently improves over the encoder-only baseline, and using multiple source metrics gives the best performance. These results indicate that multi-metric soft distributions can provide complementary transferable knowledge while reducing the risk of overfitting to conflicting source-metric labels.

\begin{figure}[tp!]
    \centering
    \includegraphics[width=1\linewidth]{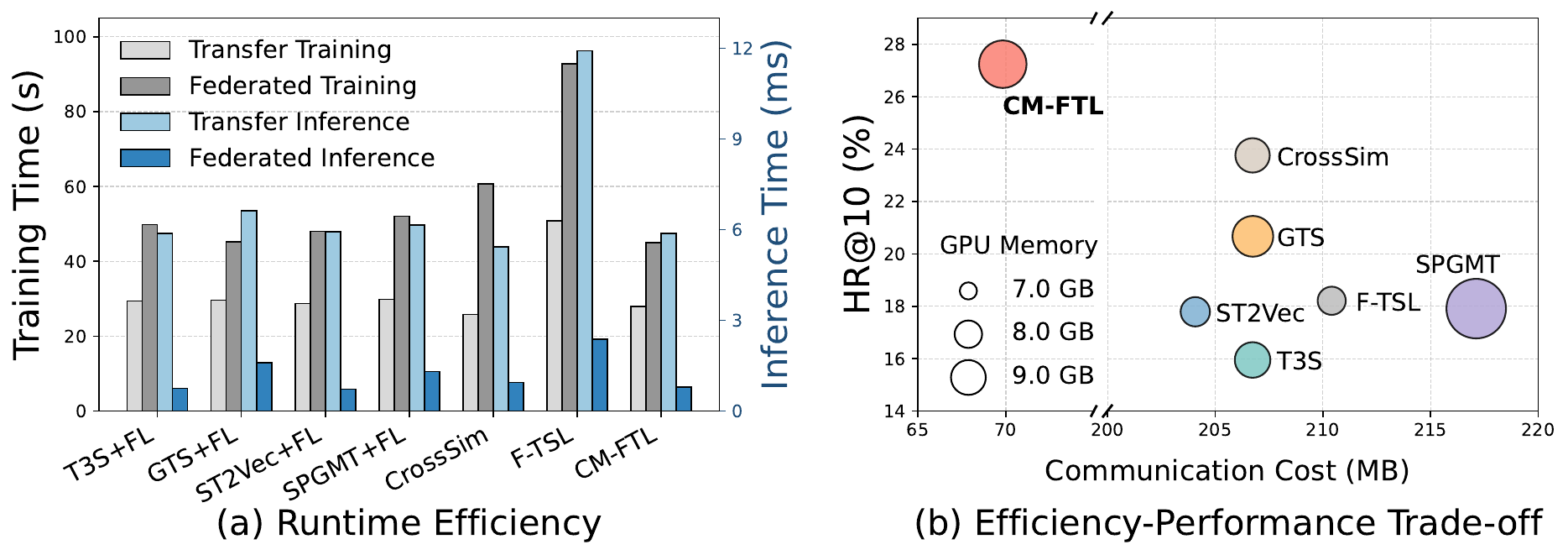}
    \caption{
    Efficiency performance trade-off analysis of different methods.
    }
    \label{fig:efficiency}
\end{figure}

\noindent \textbf{Efficiency Analysis.}
Figure~\ref{fig:efficiency} compares the efficiency of different methods from runtime, communication, and resource perspectives. CM-FTL achieves the lowest communication cost, reducing the average communication overhead by 66.5\% compared with the baselines. Meanwhile, CM-FTL also obtains the lowest federated training time and competitive transfer-stage runtime. In the efficiency-performance trade-off plot, CM-FTL is located in the upper-left region, indicating that it achieves favorable predictive performance with substantially lower communication cost. Its GPU memory usage remains comparable to most baselines.

\begin{figure}[tp!]
    \centering
    \includegraphics[width=1\linewidth]{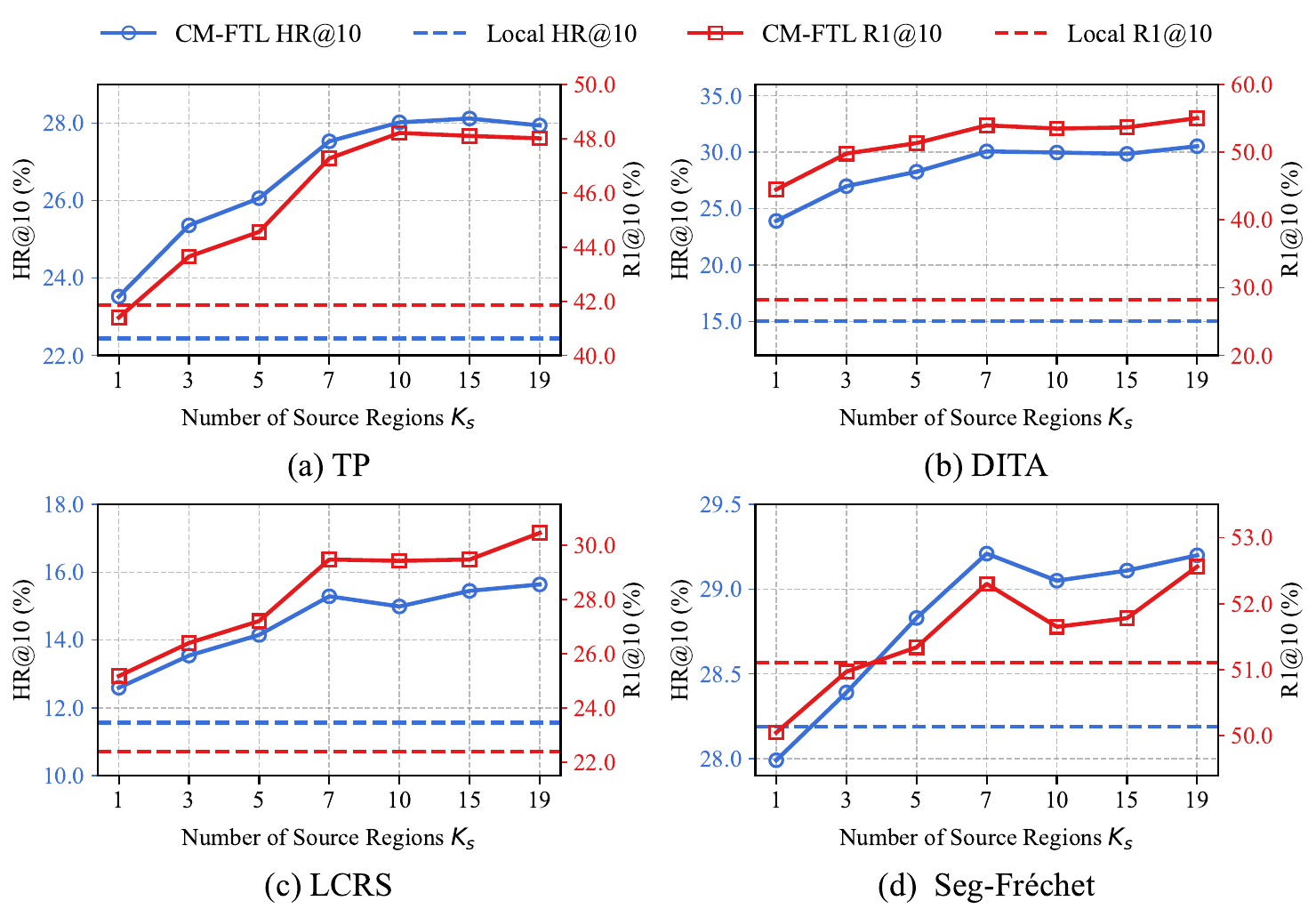}
    \caption{
    Effect of the number of source regions on the Beijing dataset under different trajectory distance measures.
    }
    \label{fig:num_region}
\end{figure}

\noindent \textbf{Effect of Source Client Number.}
We study the influence of the number of source regions $K_s$ on cross-region transfer performance. As shown in Figure~\ref{fig:num_region}, increasing $K_s$ generally improves retrieval accuracy across different trajectory distance measures. The average HR@10 increases from 22.00\% with 1 source region to 25.93\% with 19 source regions, while the average R1@10 improves from 40.28\% to 46.74\%. The gains are more pronounced when $K_s$ increases from 1 to 7, indicating that additional source regions provide useful transferable trajectory structures. After $K_s=7$, the improvement becomes marginal and occasionally fluctuates, suggesting that transferable knowledge gradually saturates and that excessive heterogeneous regions may introduce mild noise.

\begin{figure}[tp!]
    \centering
    \includegraphics[width=1\linewidth]{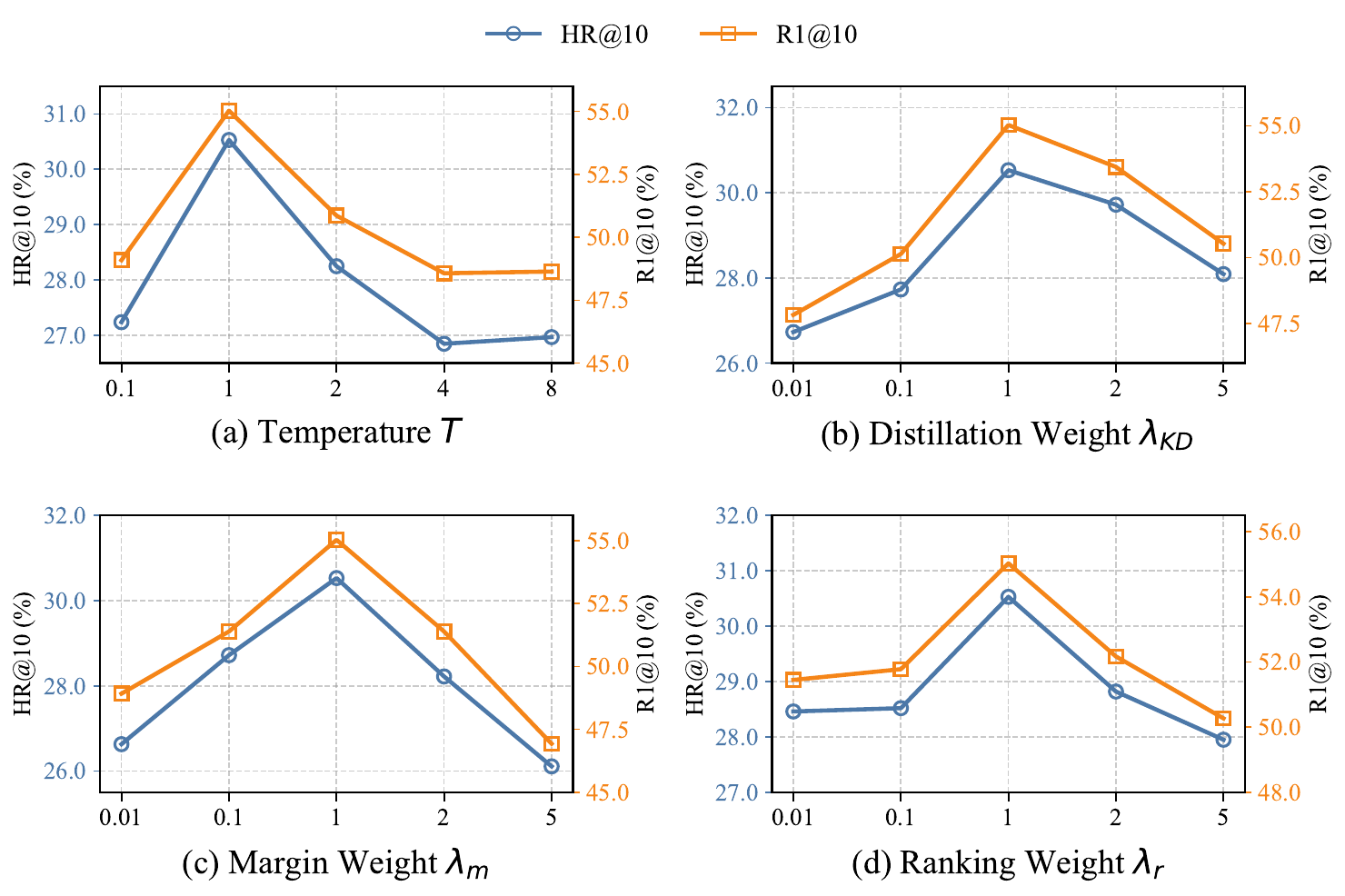}
    \caption{
    Hyperparameter sensitivity analysis of CM-FTL on the Beijing dataset with the DITA metric.
    }
    \label{fig:hyperparm}
\end{figure}

\noindent \textbf{Hyperparameter Analysis.}
Figure~\ref{fig:hyperparm} reports the hyperparameter sensitivity on Beijing-DITA.
Overall, CM-FTL achieves the best performance when the temperature and loss weights are set to moderate values, i.e., $T$ = 1, $\lambda_{KD}$ = 1, $\lambda_m$ = 1, and $\lambda_r$ = 1, reaching 30.53\% with HR@10 and 55.03\% with R1@10.
Both overly small and overly large values lead to performance degradation, indicating that the distillation, ranking, and margin objectives need to be properly balanced.
In particular, increasing $\lambda_{KD}$ or $\lambda_m$ beyond 1 weakens the performance, suggesting that excessive auxiliary supervision may dominate the hard matching objective.
The results demonstrate that CM-FTL is robust within a reasonable hyperparameter range while benefiting from a balanced combination of the proposed loss terms.

\section{Conclusion}
In this paper, we propose CM-FTL, a federated transfer learning framework that supports both cross-region and cross-metric knowledge transfer. In the federated stage, CM-FTL employs a dual-graph trajectory encoder to capture both global road-network structures and local mobility patterns, and enables communication-efficient collaborative learning by sharing a general trajectory encoder. In the transfer stage, CM-FTL further adapts transferable knowledge from source regions and source metrics to a data-sparse target region and target metric through trajectory ranking knowledge distillation. Extensive experiments on two real-world datasets demonstrate that CM-FTL achieves superior performance in cross-region and cross-metric trajectory similarity learning.

\section{Acknowledgments}
This research was supported by Zhejiang Provincial Natural Science Foundation of China under Grant No. LQN26F020063.

\bibliography{aaai2027}

\clearpage
\newpage
\appendix
\setcounter{secnumdepth}{2}
\section{Appendix}
\subsection{Dataset Details and Preprocessing}
\label{appendix:dataset}
We use two real-world road-network trajectory datasets, Beijing\footnote{\url{https://www.microsoft.com/en-us/research/publication/t-drive-drivingdirections-based-on-taxi-trajectories/}} and Porto\footnote{\url{https://archive.ics.uci.edu/ml/datasets/Taxi+Service+Trajectory++Prediction+Challenge,+ECML+PKDD+2015}}. Each raw GPS trajectory is map-matched~\cite{newson2009hidden} to the corresponding road network and represented as a road-node sequence with matched geographic coordinates. We discard trajectories with fewer than 10 matched road nodes and randomly sample 50,000 valid trajectories from each dataset using a fixed random seed.

To simulate federated cross-region learning, we partition each dataset into 20 clients according to trajectory starting locations. We divide the spatial range of starting points into a $40 \times 40$ grid and greedily assign grid cells to clients to balance the number of trajectories across clients. Pairwise trajectory distance matrices are then computed locally within each client under TP, DITA, LCRS, and Seg-Fr\'echet distance. Unreachable road-network node pairs are treated as invalid. During data loading, trajectories without enough valid distance entries are further removed: training trajectories must have more than $2P$ valid candidates, where $P=10$, and evaluation trajectories must have more than 50 valid candidates for top-50 retrieval.

\subsection{Baseline Implementation}
We compare CM-FTL with two groups of baselines: centralized trajectory similarity learning models adapted to the federated setting, and federated trajectory similarity learning methods.
The detailed information of the baseline models is as follows:

\noindent \textbf{T3S+FL.} \cite{yang2021t3s}.
\quad
T3S is a neural trajectory similarity learning model that combines recurrent sequence modeling and self-attention to capture trajectory-level sequential dependencies and pairwise interactions. We adapt it to the federated setting by training local T3S models on each source client and aggregating model parameters with FedAvg.

\noindent \textbf{GTS+FL.} \cite{han2021graph}.
\quad
GTS learns road-network-aware trajectory representations by modeling graph structure and trajectory sequences, typically using graph-based embeddings and sequential encoders. We use the same client partition and local trajectory distance supervision, and apply FedAvg to obtain a federated GTS baseline.

\noindent \textbf{ST2Vec+FL.}\footnote{\url{https://github.com/ZJU-DAILY/ST2Vec}} \cite{fang2022spatio}.
\quad
ST2Vec jointly models spatial paths and temporal or sequential trajectory patterns for road-network-constrained trajectory similarity learning. We adapt ST2Vec with the same federated training protocol, where each client trains on local trajectories and the server aggregates model parameters using FedAvg.

\noindent \textbf{SPGMT+FL.} \cite{yang2025structure}.
\quad
SPGMT learns trajectory representations by incorporating both local structural information and global positional information of road-network nodes. Since SPGMT is originally designed for centralized trajectory similarity learning, we extend it with FedAvg under the same client split, training/validation/test split, and similarity labels.

\noindent \textbf{CrossSim.} \cite{cao2025crosssim}.
\quad
CrossSim is a federated trajectory similarity learning method designed for cross-system trajectory retrieval. It learns trajectory representations under privacy-preserving constraints by combining local representation learning with federated similarity learning. We evaluate it under the same regional client partition and distance-based retrieval protocol.

\noindent \textbf{F-TSL.}\footnote{\url{https://github.com/MiaoHaoSunny/F-TSL}} \cite{miao2025federated}.
\quad
F-TSL is a federated trajectory similarity learning method that addresses client heterogeneity through local spatio-temporal representation learning and server-side aggregation, such as client clustering or hierarchical aggregation. We run it using the same source clients, target client, local data split, and evaluation metrics as CM-FTL.

For all baselines, we use the same preprocessed trajectories, road-network representation, client partition, train/validation/test split, and trajectory-distance supervision as CM-FTL. For centralized baselines adapted with FL, only model parameters are communicated, while raw trajectories and distance matrices remain local to each client. Hyperparameters are selected according to the original papers when available and otherwise tuned on the validation set under the same search budget.

\subsection{Implementation Details}
Following prior work~\cite{fang2022spatio}, we split each dataset into training, validation, and test sets with a ratio of 3:1:6. Unless otherwise specified, all methods use the same preprocessed trajectories, client partition, data split, distance supervision, and evaluation protocol. For CM-FTL, the node embedding dimension is 64 and the trajectory hidden dimension is 128. Both the road-topology and mobility-transition encoders output 64-dimensional node representations. The sequence module uses a one-layer LSTM with positional encoding. The Transformer encoder uses 4 attention heads, one layer, feed-forward dimension 512, and dropout rate 0.3.

For road-network node initialization, we train 64-dimensional Node2Vec embeddings with walk length 20, context size 10, 10 walks per node, one negative sample, and $p=q=1$. Each anchor trajectory uses $P=10$ positive trajectories. The training and evaluation batch sizes are 20 and 128, respectively. All models are optimized by Adam with learning rate $10^{-3}$ and weight decay $10^{-4}$. The triplet margin and regularization weight are set to 1.0 and 0.01.

In the federated stage, clients 1--19 are used as source clients and client 0 is reserved as the target client. The federated model is trained for 100 communication rounds with one local epoch per round. Only model parameters are communicated, while raw trajectories and local distance matrices remain private. In the transfer stage, the target model is initialized from the federated model and trained for 50 epochs. Only 10\% of the target client's training trajectories are used for adaptation, and the full target test set is used for evaluation. Each experiment is repeated three times with different random seeds, and we report the run achieving the best validation performance.

For cross-metric transfer, source metric heads serve as teachers to provide soft ranking supervision. We use a mixed objective combining hard supervised loss, target ranking loss, margin loss, and cross-metric distillation loss, with weights 1.0, 1.0, 1.0, and 1.0, respectively. The distillation temperature is 1.0. For target-only local training, all models are trained from scratch with the same 10\% target training data and evaluated on the full target test set.

\subsection{Experiment Environment}
All experiments are conducted on a Linux server with an Intel(R) Xeon(R) Gold 6226R CPU, 10 NVIDIA RTX 3090 24GB GPUs, and 200GB memory, using Python 3.10.0 and PyTorch 2.4.1.

\begin{algorithm}[t]
\small
\caption{Training Procedure of CM-FTL}
\label{alg:cmftl}
\begin{algorithmic}[1]
\REQUIRE Source datasets $\{\mathcal{D}_r\}_{r\in\mathcal{R}_s}$,
source metrics $\mathcal{M}_s$, few-shot target dataset
$\mathcal{D}_t^{\mathrm{few}}$, and target metric $m_t$
\REQUIRE Federated rounds $K_{\mathrm{FL}}$ and transfer epochs
$K_{\mathrm{TR}}$
\ENSURE Adapted target model $F_t$

\STATE Initialize global encoder $\theta^{(0)}$ and
metric-specific heads $\{A_{r,m}\}$
\FOR{$k=0$ to $K_{\mathrm{FL}}-1$}
    \STATE Broadcast $\theta^{(k)}$ to selected source regions
    \FOR{each source region $r$ in parallel}
        \STATE $(\theta_r,\{A_{r,m}\})\leftarrow
        \textsc{LocalUpdate}
        (\theta^{(k)},\mathcal{D}_r,\mathcal{M}_s)$
        \STATE Upload $\theta_r$ and retain
        $\{A_{r,m}\}$ locally
    \ENDFOR
    \STATE $\theta^{(k+1)}\leftarrow
    \sum_{r}\alpha_r\theta_r$
\ENDFOR

\STATE $\theta^\star\leftarrow\theta^{(K_{\mathrm{FL}})}$
\STATE Each source region $r$ uploads
$\{A_{r,m}\}_{m\in\mathcal{M}_s}$ once
\STATE $\bar{A}_m\leftarrow\sum_{r}\alpha_r A_{r,m}$
for each $m\in\mathcal{M}_s$
\STATE $\mathcal{T}\leftarrow
\textsc{BuildTeacherBank}(\theta^\star,\{\bar{A}_m\})$
\STATE Initialize target student $F_t$ with $\theta^\star$
and a target head $A_t$

\FOR{$e=1$ to $K_{\mathrm{TR}}$}
    \FOR{each target batch $\mathcal{B}_t
    \in\mathcal{D}_t^{\mathrm{few}}$}
        \STATE Compute student predictions on $\mathcal{B}_t$
        \STATE $\mathbf{q}^{T}\leftarrow
        \textsc{TeacherAggregate}(\mathcal{T},\mathcal{B}_t)$
        \STATE Compute $\mathcal{L}_{\mathrm{hard}}$,
        $\mathcal{L}_{\mathrm{rank}}$,
        $\mathcal{L}_{\mathrm{margin}}$, and
        $\mathcal{L}_{\mathrm{KD}}$
        \STATE $\mathcal{L}\leftarrow
        \mathcal{L}_{\mathrm{hard}}
        +\lambda_r\mathcal{L}_{\mathrm{rank}}
        +\lambda_m\mathcal{L}_{\mathrm{margin}}
        +\lambda_{\mathrm{KD}}\mathcal{L}_{\mathrm{KD}}$
        \STATE Update the student encoder and $A_t$ using
        $\nabla\mathcal{L}$; keep $\mathcal{T}$ frozen
    \ENDFOR
\ENDFOR
\RETURN $F_t$
\end{algorithmic}
\end{algorithm}

\subsection{Training Procedure of CM-FTL}
Algorithm~\ref{alg:cmftl} summarizes the two-stage training procedure of CM-FTL. During federated learning, \textsc{LocalUpdate} jointly optimizes the shared trajectory encoder and metric-specific heads over all source metrics. In each round, only the encoder parameters are uploaded and aggregated, while the metric-specific heads remain local during federated training; raw trajectories never leave the clients. After the final round, each source region uploads its heads once, and the server averages them per metric (Lines~11--12). During target adaptation, the global encoder initializes the target student together with a target head $A_t$, and \textsc{BuildTeacherBank} constructs frozen teachers from the per-metric averaged heads. \textsc{TeacherAggregate} combines their soft ranking distributions to supervise the target model. The student is then optimized using the hard similarity, target-ranking, margin, and knowledge-distillation losses defined in the main paper.

\paragraph{Head transfer and teacher construction.}
During federated training (Lines 2--9), only the shared encoder is exchanged in each round, and the metric-specific heads $\{A_{r,m}\}$ stay on the source clients. Keeping heads local in this stage serves two purposes: it limits per-round communication to the encoder, and it lets each head fit the region's own metric supervision, so that the aggregated encoder captures metric-agnostic structure rather than averaged metric-specific decision rules. After the final round, each source region uploads its heads once. Since all heads are trained on top of the same broadcast encoder, the server aggregates them per metric, $\bar{A}_m=\sum_r \alpha_r A_{r,m}$, using the weights $\alpha_r$, and sends the bank $\{\bar{A}_m\}_{m\in\mathcal{M}_s}$ to the target region together with $\theta^\star$. Each teacher is the frozen pair $(\theta^\star,\bar{A}_m)$; teachers are never updated during adaptation, and only the student encoder and the target head are trained.

\paragraph{Why heads are shared only after training.}
The non-IID argument for keeping heads local concerns how heads are fitted during federated optimization; it does not require the heads to be accurate predictors in the target region. In the transfer stage, teachers only provide soft ranking distributions that act as an auxiliary prior through $\mathcal{L}_{\mathrm{KD}}$, while the target-metric losses $\mathcal{L}_{\mathrm{hard}}$, $\mathcal{L}_{\mathrm{rank}}$ and $\mathcal{L}_{\mathrm{margin}}$ remain the primary supervision. Averaging across regions reduces the bias of any single source region, and when the teacher distributions are combined, teachers whose rankings disagree with the target positive--negative order receive smaller weights. Consistent with this role, the teachers alone are weak on the target region (HR@10 of 0.0891, 0.0835 and 0.1011 for the TP, DITA and LCRS teachers when Seg-Fr\'echet is the target metric on Beijing), yet distilling their soft distributions improves the student from 0.2463 to 0.2920.

\subsection{Target-only Local Training Results}
To further evaluate the difficulty of the sparse-target setting, we report target-only local training results in Table~\ref{tab:local_training_results}. All local baselines are trained from scratch using only 10\% of the target client's training trajectories and are evaluated on the full target test set. No source-region data, federated aggregation, or cross-metric teacher model is used in this setting. Therefore, this experiment isolates how well each model can learn from limited target-region supervision alone.

As shown in Table~\ref{tab:local_training_results}, target-only training leads to substantially lower performance than the full CM-FTL model reported in the main results. For example, on Beijing-TP, the target-only CM-FTL variant obtains 22.44\% HR@10, while the full CM-FTL achieves 27.24\%. On Porto-DITA, the target-only CM-FTL variant obtains 12.90\% HR@10, compared with 20.76\% for the full CM-FTL. These results demonstrate that the improvement of CM-FTL is not merely due to model capacity, but comes from transferring useful structural and ranking knowledge from source regions and source metrics.

\subsection{Complete Ablation Study}
\begin{figure*}[t]
\centering
\includegraphics[width=\textwidth]{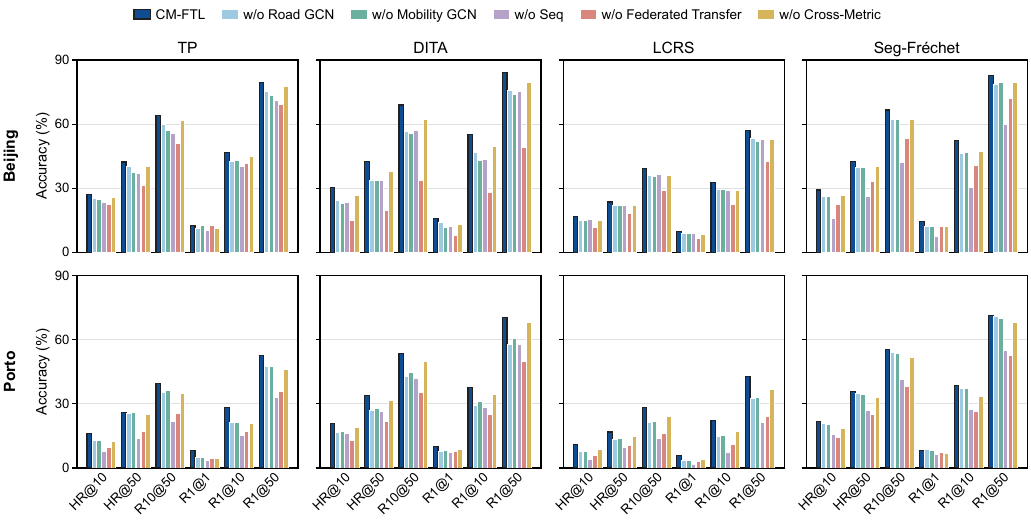}
\caption{Complete ablation results of CM-FTL on Beijing (top) and Porto (bottom) for the four target metrics.}
\label{fig:ablation_com}
\end{figure*}

We provide the complete ablation results in Figure~\ref{fig:ablation_com}. We compare CM-FTL with five variants: w/o Road GCN removes the road-topology graph branch, w/o Mobility GCN removes the mobility-transition graph branch, w/o Seq removes the sequence modeling module, w/o Federated Transfer removes source-region federated transfer and trains only on the sparse target data, and w/o Cross-Metric removes cross-metric teacher distillation. All variants use the same data split, client partition, target sparsity ratio, and evaluation protocol.

The results show that removing any component generally degrades performance, confirming that each module contributes to the final model. The largest drop often comes from removing federated transfer. For instance, on Beijing-DITA, HR@10 decreases from 30.53\% to 15.03\% when federated transfer is removed. This is because the target region is intentionally sparse, and training only on limited target data provides insufficient supervision for learning reliable trajectory representations and ranking boundaries. Federated transfer introduces source-region knowledge that shares high-level mobility regularities, road-structure semantics, and metric-invariant matching patterns with the target region, thereby acting as both additional supervision and a regularizer against overfitting to sparse target observations.

The sequence modeling module is also critical. In several cases, removing the sequence module leads to even worse results than removing federated transfer. This suggests that source-region transfer is effective only when the target-side encoder can still represent the ordered structure of trajectories. Without sequence modeling, the model mainly relies on graph-based or aggregated spatial signals and loses fine-grained temporal-order information, such as visiting order, local transition patterns, and trajectory shape evolution. As a result, transferred knowledge cannot be well aligned with the target metric space and may provide limited benefit. This explains why w/o Seq performs particularly poorly on sequence-sensitive metrics and datasets.

Removing cross-metric transfer also consistently hurts performance, showing that metric-specific teacher models provide complementary ranking knowledge for the target metric. Since different trajectory similarity metrics emphasize different aspects of trajectory matching, cross-metric distillation helps CM-FTL absorb useful inductive biases from related metrics rather than learning each sparse target metric in isolation.

\subsection{Effect of the Number of Source Regions}
As shown in Table~\ref{tab:source_region_number}, increasing the number of source regions generally improves performance on the Beijing dataset. Compared with the target-only local setting, using source regions consistently yields better retrieval accuracy, confirming the value of cross-region knowledge transfer under target-region data sparsity. The gains are more significant when $K_s$ increases from 1 to 7 or 10, indicating that additional source regions provide complementary road-structure and mobility-pattern information. When more regions are added, the improvement becomes marginal and occasionally fluctuates, suggesting that the transferable knowledge gradually saturates and that heterogeneous source regions may introduce mild noise. Overall, CM-FTL remains robust across different numbers of source regions and consistently benefits from federated transfer.

\subsection{Negative Transfer Analysis}
Complete Analysis of Negative Transfer. Table~\ref{tab:negative_transfer} extends the comparison of transfer strategies to both datasets, all four target metrics, and all six evaluation measures. Soft KD consistently achieved the best result, Encoder only ranked second, and Hard KD performed worst in all 48 dataset--target-metric--evaluation combinations. Descriptively averaging the relative changes across these entries, removing soft distribution transfer reduced performance by 18.0\%, whereas replacing soft distributions with hard pseudo labels produced a substantially larger reduction of 37.9\%. Crucially, Hard KD underperformed Encoder only in every comparison. This consistent ordering separates the absence of beneficial transfer from genuine negative transfer: the encoder-only results show the performance lost when source-metric distributions are unavailable, while the additional degradation caused by Hard KD shows that directly transferring discrete source-metric decisions introduces conflicting supervision. These results support the use of soft ranking distributions to preserve cross-metric uncertainty and mitigate negative transfer under heterogeneous trajectory metrics.

\subsection{Limitations and Future Work}

This work has several limitations. Our experiments are based on two road-network trajectory datasets and geographically simulated clients, which may not fully capture the diversity of real-world federated trajectory services. CM-FTL also relies on map-matched trajectories and locally computed distance supervision, so its performance may be affected by map-matching errors, incomplete road networks, or noisy trajectories. In addition, although raw trajectories remain local, we do not explicitly incorporate differential privacy, secure aggregation, or communication compression.

Future work will evaluate CM-FTL on more cities and mobility scenarios, study adaptive source-region selection to reduce negative transfer, and integrate stronger privacy-preserving and communication-efficient mechanisms. We also plan to extend CM-FTL to online settings with streaming trajectories and dynamically changing road networks.

\begin{table*}[!h]
\centering
\scriptsize
\setlength{\tabcolsep}{2.2pt}
\renewcommand{\arraystretch}{0.8}
\caption{Target-only local training results. All methods are trained using only 10\% of the target client's training data and evaluated on the full target test set.}
\label{tab:local_training_results}
\resizebox{\textwidth}{!}{
\begin{tabular}{llcccccc cccccc}
\toprule
\multicolumn{2}{c}{} & \multicolumn{6}{c}{TP} & \multicolumn{6}{c}{DITA} \\
\cmidrule(lr){3-8}\cmidrule(lr){9-14}
Dataset & Method & HR@10 & HR@50 & R10@50 & R1@1 & R1@10 & R1@50 & HR@10 & HR@50 & R10@50 & R1@1 & R1@10 & R1@50 \\
\midrule
Beijing & T3S & 0.1090 & 0.2001 & 0.2806 & 0.0358 & 0.1801 & 0.3666 & 0.1014 & 0.1481 & 0.2118 & 0.0303 & 0.1587 & 0.2571 \\
Beijing & GTS & 0.1552 & \second{0.2676} & 0.3870 & 0.0718 & 0.2581 & 0.5066 & 0.1283 & 0.1763 & 0.2695 & 0.0456 & 0.2170 & 0.3307 \\
Beijing & ST2Vec & \second{0.1687} & 0.2486 & \second{0.4164} & \second{0.0841} & \second{0.3218} & \second{0.5568} & \second{0.1395} & \second{0.1863} & \second{0.2953} & \best{0.0803} & \second{0.2425} & \second{0.4028} \\
Beijing & SPGMT & 0.1602 & 0.2470 & 0.3722 & 0.0799 & 0.2751 & 0.5013 & 0.1148 & 0.1688 & 0.2454 & 0.0629 & 0.1858 & 0.3209 \\
Beijing & CM-FTL-local & \best{0.2244} & \best{0.3121} & \best{0.5110} & \best{0.1269} & \best{0.4186} & \best{0.6910} & \best{0.1503} & \best{0.1955} & \best{0.3379} & \second{0.0786} & \best{0.2827} & \best{0.4925} \\
\midrule
Porto & T3S & 0.0779 & 0.1394 & 0.1905 & 0.0312 & 0.1092 & 0.2391 & 0.0691 & 0.1201 & 0.1607 & 0.0299 & 0.1041 & 0.2059 \\
Porto & GTS & \second{0.0979} & \best{0.1829} & \second{0.2488} & \second{0.0349} & 0.1474 & \second{0.3157} & \second{0.1000} & \second{0.1659} & \second{0.2261} & \second{0.0373} & \second{0.1491} & 0.2807 \\
Porto & ST2Vec & 0.0896 & 0.1674 & 0.2256 & 0.0299 & 0.1352 & 0.2790 & 0.0905 & 0.1540 & 0.2056 & 0.0371 & 0.1312 & 0.2532 \\
Porto & SPGMT & \best{0.0989} & \second{0.1812} & 0.2465 & 0.0334 & \second{0.1491} & 0.3111 & 0.0907 & 0.1639 & 0.2218 & 0.0293 & 0.1349 & \second{0.2857} \\
Porto & CM-FTL-local & 0.0957 & 0.1718 & \best{0.2572} & \best{0.0452} & \best{0.1697} & \best{0.3592} & \best{0.1290} & \best{0.2194} & \best{0.3526} & \best{0.0762} & \best{0.2499} & \best{0.5003} \\
\midrule
\multicolumn{2}{c}{} & \multicolumn{6}{c}{LCRS} & \multicolumn{6}{c}{Seg-Fr\'echet} \\
\cmidrule(lr){3-8}\cmidrule(lr){9-14}
Dataset & Method & HR@10 & HR@50 & R10@50 & R1@1 & R1@10 & R1@50 & HR@10 & HR@50 & R10@50 & R1@1 & R1@10 & R1@50 \\
\midrule
Beijing & T3S & 0.0603 & 0.1195 & 0.1857 & 0.0320 & 0.1205 & 0.2827 & 0.0959 & 0.1652 & 0.2643 & 0.0445 & 0.1873 & 0.3951 \\
Beijing & GTS & 0.0631 & 0.1233 & 0.1910 & 0.0310 & 0.1231 & 0.2884 & 0.0979 & 0.1696 & 0.2704 & 0.0474 & 0.1866 & 0.4006 \\
Beijing & ST2Vec & \second{0.1145} & \second{0.1729} & \second{0.2806} & \best{0.0669} & \second{0.2199} & \second{0.4167} & 0.1687 & 0.2486 & 0.4151 & 0.0976 & 0.3349 & 0.6071 \\
Beijing & SPGMT & 0.0993 & 0.1684 & 0.2721 & 0.0480 & 0.1881 & 0.4076 & \second{0.2119} & \second{0.3240} & \second{0.5087} & \second{0.1168} & \second{0.3979} & \second{0.6896} \\
Beijing & CM-FTL-local & \best{0.1156} & \best{0.1831} & \best{0.2933} & \second{0.0658} & \best{0.2238} & \best{0.4285} & \best{0.2247} & \best{0.3338} & \best{0.5349} & \best{0.1209} & \best{0.4076} & \best{0.7232} \\
\midrule
Porto & T3S & 0.0347 & 0.0659 & 0.1015 & 0.0119 & 0.0622 & 0.1518 & 0.1043 & 0.1931 & 0.2708 & 0.0399 & 0.1762 & 0.3643 \\
Porto & GTS & \second{0.0519} & \second{0.1005} & \second{0.1555} & \second{0.0201} & \second{0.0955} & \second{0.2323} & 0.1229 & 0.2403 & \second{0.3688} & 0.0389 & 0.2183 & \second{0.4831} \\
Porto & ST2Vec & 0.0467 & 0.0938 & 0.1420 & 0.0198 & 0.0815 & 0.2051 & \second{0.1337} & \second{0.2488} & 0.3680 & \second{0.0570} & \second{0.2310} & 0.4761 \\
Porto & SPGMT & 0.0475 & 0.0980 & 0.1489 & 0.0177 & 0.0837 & 0.2210 & 0.1243 & 0.2385 & 0.3551 & 0.0452 & 0.2135 & 0.4466 \\
Porto & CM-FTL-local & \best{0.0578} & \best{0.1069} & \best{0.1614} & \best{0.0303} & \best{0.1109} & \best{0.2428} & \best{0.1429} & \best{0.2495} & \best{0.3821} & \best{0.0740} & \best{0.2670} & \best{0.5259} \\
\bottomrule
\end{tabular}
}
\end{table*}

\begin{table*}[t]
\centering
\scriptsize
\setlength{\tabcolsep}{8pt}
\renewcommand{\arraystretch}{0.9}
\caption{Effect of the number of source regions $K_s$ on the Beijing dataset. Local denotes target-only training without source regions. The best and second-best results in each column are marked in bold and underlined, respectively.}
\label{tab:source_region_number}

\begin{tabular}{lcccccc cccccc}
\toprule
\multirow{2}{*}{$K_s$}
& \multicolumn{6}{c}{TP}
& \multicolumn{6}{c}{DITA} \\
\cmidrule(lr){2-7}\cmidrule(lr){8-13}
& HR@10 & HR@50 & R10@50 & R1@1 & R1@10 & R1@50
& HR@10 & HR@50 & R10@50 & R1@1 & R1@10 & R1@50 \\
\midrule
1  & 0.2352 & 0.3698 & 0.5602 & 0.1114 & 0.4140 & 0.7127 & 0.2391 & 0.3463 & 0.5764 & 0.1266 & 0.4449 & 0.7468 \\
3  & 0.2536 & 0.3988 & 0.6042 & 0.1240 & 0.4365 & 0.7611 & 0.2699 & 0.3851 & 0.6298 & 0.1382 & 0.4979 & 0.7966 \\
5  & 0.2606 & 0.4092 & 0.6176 & 0.1245 & 0.4456 & 0.7747 & 0.2827 & 0.3965 & 0.6481 & 0.1484 & 0.5134 & 0.8225 \\
7  & 0.2753 & 0.4241 & 0.6436 & 0.1266 & 0.4727 & 0.7965 & \second{0.3007} & 0.4183 & \second{0.6789} & \second{0.1535} & \second{0.5396} & 0.8374 \\
10 & \second{0.2802} & \second{0.4302} & \second{0.6527} & \best{0.1332} & \best{0.4821} & \best{0.8085} & 0.2997 & \second{0.4184} & 0.6785 & 0.1532 & 0.5348 & \second{0.8387} \\
15 & \best{0.2812} & \best{0.4314} & \best{0.6542} & 0.1255 & \second{0.4810} & \second{0.8002} & 0.2985 & 0.4163 & 0.6762 & 0.1491 & 0.5366 & 0.8341 \\
19 & 0.2724 & 0.4234 & 0.6403 & 0.1266 & 0.4677 & 0.7965 & \best{0.3053} & \best{0.4238} & \best{0.6897} & \best{0.1596} & \best{0.5503} & \best{0.8428} \\
Local & 0.2244 & 0.3121 & 0.5110 & \second{0.1269} & 0.4186 & 0.6910 & 0.1503 & 0.1955 & 0.3379 & 0.0786 & 0.2827 & 0.4925 \\
\midrule
\multirow{2}{*}{$K_s$}
& \multicolumn{6}{c}{LCRS}
& \multicolumn{6}{c}{Seg-Fr\'echet} \\
\cmidrule(lr){2-7}\cmidrule(lr){8-13}
& HR@10 & HR@50 & R10@50 & R1@1 & R1@10 & R1@50
& HR@10 & HR@50 & R10@50 & R1@1 & R1@10 & R1@50 \\
\midrule
1  & 0.1259 & 0.1794 & 0.2990 & 0.0728 & 0.2517 & 0.4483 & 0.2799 & 0.4184 & 0.6520 & 0.1428 & 0.5005 & 0.8151 \\
3  & 0.1354 & 0.1931 & 0.3238 & 0.0754 & 0.2639 & 0.4821 & 0.2839 & 0.4141 & 0.6463 & 0.1410 & 0.5097 & 0.8190 \\
5  & 0.1415 & 0.2124 & 0.3474 & 0.0835 & 0.2720 & 0.5177 & 0.2883 & \second{0.4264} & 0.6631 & \best{0.1458} & 0.5134 & 0.8241 \\
7  & 0.1529 & 0.2258 & \second{0.3702} & \second{0.0944} & \second{0.2947} & \second{0.5480} & \best{0.2921} & \best{0.4284} & \best{0.6701} & 0.1452 & \second{0.5230} & \best{0.8376} \\
10 & 0.1499 & 0.2234 & 0.3646 & 0.0863 & 0.2942 & 0.5405 & 0.2905 & 0.4239 & 0.6608 & 0.1436 & 0.5165 & 0.8238 \\
15 & \second{0.1545} & \second{0.2263} & 0.3691 & 0.0896 & \second{0.2947} & 0.5434 & 0.2911 & 0.4250 & 0.6629 & \second{0.1454} & 0.5178 & 0.8269 \\
19 & \best{0.1674} & \best{0.2362} & \best{0.3908} & \best{0.0970} & \best{0.3261} & \best{0.5687} & \second{0.2920} & \second{0.4264} & \second{0.6665} & 0.1434 & \best{0.5256} & \second{0.8291} \\
Local & 0.1156 & 0.1831 & 0.2933 & 0.0658 & 0.2238 & 0.4285 & 0.2247 & 0.3338 & 0.5349 & 0.1209 & 0.4076 & 0.7232 \\
\bottomrule
\end{tabular}

\end{table*}

\begin{table*}[t]
\centering
\small
\setlength{\tabcolsep}{4pt}
\begin{tabular}{lllcccccc}
\toprule
Dataset & Target metric & Transfer strategy
& HR@10 & HR@50 & R10@50 & R1@1 & R1@10 & R1@50 \\
\midrule

\multirow{12}{*}{Beijing}
& \multirow{3}{*}{TP}
& Soft KD      & \best{0.2724} & \best{0.4234} & \best{0.6403} & \best{0.1266} & \best{0.4677} & \best{0.7965} \\
&& Encoder only & \second{0.2424} & \second{0.3807} & \second{0.5778} & \second{0.1092} & \second{0.4164} & \second{0.7262} \\
&& Hard KD      & 0.2063 & 0.3273 & 0.5066 & 0.1004 & 0.3574 & 0.6675 \\
\cmidrule(lr){2-9}

& \multirow{3}{*}{DITA}
& Soft KD      & \best{0.3053} & \best{0.4238} & \best{0.6897} & \best{0.1596} & \best{0.5503} & \best{0.8428} \\
&& Encoder only & \second{0.2511} & \second{0.3652} & \second{0.6024} & \second{0.1251} & \second{0.4582} & \second{0.7863} \\
&& Hard KD      & 0.1804 & 0.2726 & 0.4484 & 0.0891 & 0.3322 & 0.6151 \\
\cmidrule(lr){2-9}

& \multirow{3}{*}{LCRS}
& Soft KD      & \best{0.1674} & \best{0.2362} & \best{0.3908} & \best{0.0970} & \best{0.3261} & \best{0.5687} \\
&& Encoder only & \second{0.1296} & \second{0.1874} & \second{0.3146} & \second{0.0726} & \second{0.2589} & \second{0.4745} \\
&& Hard KD      & 0.0966 & 0.1587 & 0.2568 & 0.0532 & 0.1927 & 0.3919 \\
\cmidrule(lr){2-9}

& \multirow{3}{*}{Seg-Fr\'echet}
& Soft KD      & \best{0.2920} & \best{0.4264} & \best{0.6665} & \best{0.1434} & \best{0.5256} & \best{0.8291} \\
&& Encoder only & \second{0.2463} & \second{0.3818} & \second{0.5960} & \second{0.1105} & \second{0.4405} & \second{0.7706} \\
&& Hard KD      & 0.1299 & 0.2077 & 0.3323 & 0.0607 & 0.2412 & 0.4898 \\
\midrule

\multirow{12}{*}{Porto}
& \multirow{3}{*}{TP}
& Soft KD      & \best{0.1631} & \best{0.2608} & \best{0.3934} & \best{0.0803} & \best{0.2845} & \best{0.5277} \\
&& Encoder only & \second{0.1207} & \second{0.2311} & \second{0.3282} & \second{0.0474} & \second{0.2001} & \second{0.4358} \\
&& Hard KD      & 0.0971 & 0.2107 & 0.2878 & 0.0330 & 0.1526 & 0.3790 \\
\cmidrule(lr){2-9}

& \multirow{3}{*}{DITA}
& Soft KD      & \best{0.2076} & \best{0.3408} & \best{0.5341} & \best{0.1017} & \best{0.3779} & \best{0.7055} \\
&& Encoder only & \second{0.1659} & \second{0.2746} & \second{0.4378} & \second{0.0803} & \second{0.2914} & \second{0.6053} \\
&& Hard KD      & 0.1521 & 0.2574 & 0.4070 & 0.0659 & 0.2593 & 0.5558 \\
\cmidrule(lr){2-9}

& \multirow{3}{*}{LCRS}
& Soft KD      & \best{0.1092} & \best{0.1683} & \best{0.2826} & \best{0.0584} & \best{0.2214} & \best{0.4268} \\
&& Encoder only & \second{0.0766} & \second{0.1349} & \second{0.2149} & \second{0.0340} & \second{0.1456} & \second{0.3304} \\
&& Hard KD      & 0.0330 & 0.0712 & 0.1035 & 0.0126 & 0.0582 & 0.1537 \\
\cmidrule(lr){2-9}

& \multirow{3}{*}{Seg-Fr\'echet}
& Soft KD      & \best{0.2167} & \best{0.3559} & \best{0.5548} & \best{0.0825} & \best{0.3862} & \best{0.7151} \\
&& Encoder only & \second{0.1871} & \second{0.3037} & \second{0.4749} & \second{0.0775} & \second{0.3364} & \second{0.6361} \\
&& Hard KD      & 0.1631 & 0.2647 & 0.4112 & 0.0677 & 0.2788 & 0.5619 \\
\bottomrule
\end{tabular}
\caption{Complete comparison of source-metric transfer strategies on both datasets and all four target metrics; in each case, the remaining three metrics serve as source metrics. Soft KD is the full CM-FTL and matches Table~2. Encoder only (a FedPer-style baseline) uses the federated encoder with target-metric supervision and no source-metric teachers. Hard KD transfers the top-ranked source-metric candidates as hard pseudo labels, whereas Soft KD distills the complete source-metric ranking distributions. Bold and underlined denote the best and second-best results in each setting.}
\label{tab:negative_transfer}
\end{table*}

\end{document}